\documentclass[letterpaper]{article}
\usepackage{aaai2027}
\usepackage[hyphens]{url}
\usepackage{graphicx}
\usepackage{natbib}
\usepackage{caption}
\usepackage{amsmath}
\usepackage{amssymb}
\usepackage{amsfonts}
\usepackage{bm}
\usepackage{multirow}
\usepackage{booktabs}
\usepackage{array}

\title{A-CORE: An Artifact Coupling Operator for Accelerated Brain MRI Reconstruction}
\author {
    Jixin Wang\textsuperscript{\rm 1,\rm 2},
    Jiangcheng Song\textsuperscript{\rm 1,\rm 2},
    Jinxian Wang\textsuperscript{\rm 2},
    Zhuotong Cai\textsuperscript{\rm 1,\rm 2}\corresponding,\\
    Zhuoqian Jiang\textsuperscript{\rm 1,\rm 2},
    Jiayi Wu\textsuperscript{\rm 1,\rm 2}, 
    Jingmin Xin\textsuperscript{\rm 1,\rm 2}\corresponding
}
\affiliations {
    \textsuperscript{\rm 1}State Key Laboratory of Human-Machine Hybrid Augmented Intelligence\\
    \textsuperscript{\rm 2}Institute of Artificial Intelligence and Robotics, Xi'an Jiaotong University\\
    \{vector, enone, 2233211134, jiangzq0326\}@stu.xjtu.edu.cn, \{zhuotong.cai, jiayi.wu, jxin\}@mail.xjtu.edu.cn
}

\begin{document}
\maketitle

\begin{abstract}
Accelerated MRI artifacts depend jointly on Fourier sampling and image content, yet the correction priors learned by many reconstruction methods are still constrained by their training acquisitions image distributions. To overcome this, we analyze the image domain spatial responses of Cartesian undersampling and find that they admit two complementary continuous representations: finite near field changes describing content-dependent local corruption and AF-dependent far field changes with long range periodic structure. Based on this observation, we propose \textbf{A-CORE}, an Artifact Coupling Operator for Accelerated Brain MRI Reconstruction in a single-coil centered Cartesian setting. Its operator-inspired branches parameterize complementary near and far field responses, while an artifact coupling (AC) module adaptively maps their proposals to weighted correction subcomponents. Their first full-grid magnitude prediction undergoes an intermediate soft data-consistency refresh before a shared second coordinate-query readout. This design contracts the intermediate sampled-frequency discrepancy and encourages the network to learn acquisition induced artifact structures, supporting generalization across sequences and modalities. Experiments on UKB, fastMRI, and IXI demonstrate leading reconstruction quality under their respective protocols, stable performance across acceleration factors, and zero-shot transfer from T1-weighted (T1w) to T2-weighted (T2w) MRI and MRA. K-space consistency and high-frequency error analyses further indicate that A-CORE agrees closely with measured data, preserves fine anatomical structure, and reduces reliance on dataset specific appearance statistics.
\end{abstract}

\section{Introduction}
The research paradigm in accelerated magnetic resonance imaging (MRI) reconstruction has shifted from generic image restoration to physics-informed inverse problem formulations that explicitly model the acquisition process~\cite{Wang2024KnowledgeDriven}. Here, undersampling artifacts are structured errors caused by incomplete k-space acquisition, appearing as aliasing, streaking, or loss of high-frequency detail. Their form mainly depends on sampling pattern and protocol, so simplified retrospective masks may not represent clinical degradation~\cite{khateri2025mri}. These artifacts may obscure lesions, distort tissue boundaries, or create nonphysical structures, compromising quantification and diagnostic confidence. Accordingly, artifact correction should be embedded in reconstruction and constrained by the forward model, while decomposition by manifestation or physical origin can convert the coupled problem into tractable subproblems~\cite{Heckel2024DeepReconstruction,Levac2024MotionCorrection}.

The effect of undersampling artifacts on an image is complex and content-dependent because missing frequencies generate superimposed responses that extend over long spatial ranges in the image domain, where they are jointly modulated by the image spectrum and local structure. This interaction creates a high dimensional and strongly coupled mapping among the AF condition within a fixed mask family, image content, and resulting distortion, which is difficult for a single model to represent across diverse modalities, sequences, and acceleration factors (AFs).

To avoid modeling this complex mapping directly, existing methods commonly rely on implicit priors or fixed degradation assumptions. DUNs use sampling operators and data-consistency constraints to describe artifact formation, they implicitly encode the content-dependent effects of distortion within learned priors~\cite{Aggarwal2019MoDL}, whereas image restoration and super resolution methods typically learn a unified inverse mapping under fixed or only moderately varying degradation conditions~\cite{WaqasZamirRestormer:Restoration,Wu2023ArSSR}.

Nevertheless, these two paradigms exhibit distinct yet complementary limitations. Forward model constraints in DUNs help capture the general physical regularities of undersampling and enforce consistency with the acquired measurements, however they do not provide an explicit mechanism for characterizing and suppressing the resulting artifacts. Instead, artifact removal remains implicitly embedded in learned reconstruction priors. In contrast, image restoration and super resolution methods primarily learn image domain patterns of artifacts from the degradation distributions represented in the training data, and therefore have limited ability to generalize beyond those distributions. Consequently, neither paradigm explicitly models, from the perspective of the forward process, how an AF condition within a fixed mask family induces artifacts and how these artifacts act on image content. The absence of such an explicit artifact effect model limits generalization across AFs within that family or across image distributions~\cite{Wang2025GenCAMRI,Wang2025CMRxReconChallenge,Beauferris2022MultiCoilChallenge}.

\begin{figure}[!t]
    \centering
    \includegraphics[width=\columnwidth]{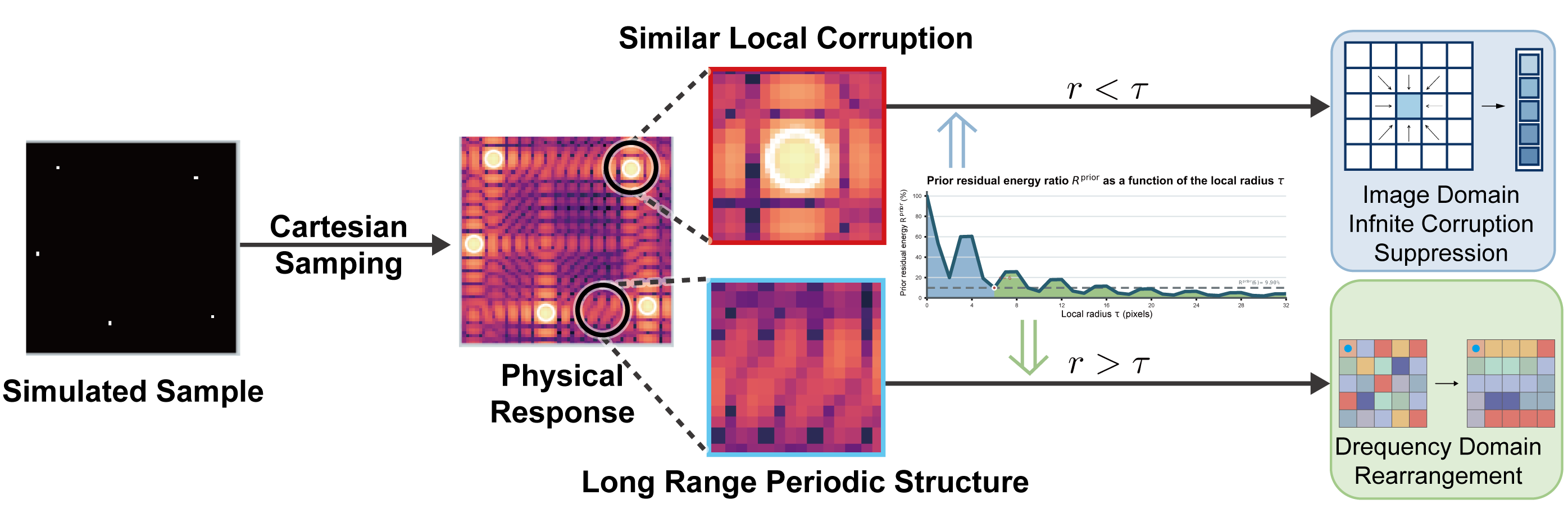}
    \caption{ Motivation for the range-based parameterization of Cartesian undersampling artifacts. The exact spatial response is partitioned into near-field interactions (\(\|r\|_\infty\leq\tau\)) and a nonlocal complement carrying mask-dependent periodic structure, motivating local image-domain and global spectral branches.}
    \label{fig:intro_artifact_decomposition}
\end{figure}

To combine the complementary strengths of physics based reconstruction and image domain restoration, as shown in Figure~\ref{fig:intro_artifact_decomposition}, we formulate an artifact oriented forward analysis that relates the sampling response to image-content differences. We partition the exact spatial response by displacement range into a finite near field term and a nonlocal far field term carrying periodic structure~\cite{Lustig2007SparseImaging,Deshmane2012ParallelImaging}. This partition motivates two complementary parameterizations: neighborhood features and relative coordinates emphasize content-dependent local variation, whereas absolute coordinates and AF-conditioned spectral context emphasize long range propagation. This decomposition separates content-dependent modulation from acquisition-dependent propagation, yielding a structured continuous representation that bridges the gap between two paradigms.

Motivated by the continuous representation capability of neural operators~\cite{Kovachki2023NeuralPdes}, we propose \textbf{A-CORE}, an Artifact Coupling Operator for Accelerated Brain MRI Reconstruction. Its local-global operator-inspired branches parameterize complementary undersampling responses across the evaluated AFs within each fixed protocol-specific mask family. An artifact coupling (AC) module maps their proposals to spatially weighted near- and far-field correction components. The resulting full-grid magnitude prediction is phase lifted, softly refreshed at the acquired frequencies, detached, and re-encoded for a shared second coordinate-query readout. The analytic decomposition serves as a structural prior instead of a branch-wise supervision target. This design promotes agreement with measured data and acquisition-induced artifact structures, supporting generalization across sequences and modalities.

In summary, our main contributions are: (1) \textbf{introduce an artifact oriented forward formulation} for the single-coil centered Cartesian setting that decomposes Fourier undersampling effects into content-dependent local responses and AF-dependent global responses, bridging physics-based constraints and image domain artifact removal. (2) propose A-CORE, an Artifact Coupling Operator for Accelerated Brain MRI Reconstruction, in which MSNO forms local response proposals, GSCO forms AF-conditioned global response proposals through a shared learnable invertible spectral transform, and AC maps them to weighted correction subcomponents before the intermediate soft refresh and final shared readout. (3) Extensive experiments on UKB, fastMRI, and IXI demonstrate leading reconstruction performance, robustness across acceleration factors, and zero-shot transfer across MR sequences.

\section{Related Work}

\noindent\textbf{Deep unfolding methods.} Deep unfolding networks (DUNs) embed the MRI forward model into trainable optimization steps, combining learned regularization with explicit data consistency updates. Deep ADMM-Net maps iterations of the alternating direction method of multipliers to a discriminatively trained network, whereas MoDL alternates a shared convolutional regularizer with numerical data consistency blocks~\cite{yang2016DeepMRI,Aggarwal2019MoDL}. More recent methods introduce implicit space updates, progressive subsampling decomposition, gradient priors, or anatomy aware regularization to improve reconstruction under severe undersampling~\cite{Jiang2024PGIUN:MRI,WangProgressiveMri,Fang2025DiggingReconstruction,He2025Anatomy-AwareMRI}. Although these approaches decompose the optimization trajectory, learned prior, or degradation severity, they do not explicitly organize the learned correction around the near field and far field spatial responses of the encoding normal operator.

\noindent\textbf{Super Resolution and Restoration Methods.} Image super resolution (SR) and restoration networks learn flexible image domain priors through residual, adversarial, or transformer architectures~\cite{Lim2017EnhancedSuper-Resolution,Yang2018DAGAN:Reconstruction,WaqasZamirRestormer:Restoration}. MRI specific extensions have coupled reconstruction with registration and SR, while coordinate based representations support arbitrary scale recovery of three dimensional MR images~\cite{Corona2021VariationalSuper-resolution,Wu2023ArSSR}. These methods are effective for recovering spatial resolution and texture, but their degradation models are primarily defined in the image domain. As a result, they do not explicitly relate local detail attenuation and nonlocal aliasing to the same measured Fourier encoding response.

\noindent\textbf{Neural operators for super resolution.} In recent years, several studies have applied neural operators to super-resolution and accelerated MRI reconstruction. SRNO treats low and high resolution images as approximations of functions on different grids and learns their mapping through Galerkin type kernel integration; hierarchical and diffusion based neural operators further incorporate multiscale or frequency aware modeling~\cite{Wei2023Super-ResolutionOperator,Luo2024HierarchicalSuper-resolution,LiuDifffno:Operator}. In MRI, LMO combines local and global function space integration, while acquisition aware neural operators have been used to accommodate different undersampling patterns and output resolutions~\cite{Li2025LMO:Reconstruction,jatyani2025unified}. Although these models incorporate local and global or multiscale interactions, they do not explicitly derive these interactions from a spatial range decomposition of the encoding normal operator or connect such a decomposition to acquired k-space measurements.

\section{Method}
\label{sec:method}

The sampling mask selects the retained Fourier bases, while its spatial response determines the range, oscillation, and periodicity of the resulting artifacts. We decompose the exact missing component into short range and long range actions and use this split as an architectural prior. The local branch forms a correction proposal from relative coordinates, encoded neighborhood features, and an AF based sampling rate prompt. The global branch forms a complementary proposal from absolute coordinates, the AF condition, and a spectral transform defined within the fixed protocol-specific mask family. AC converts both proposals into spatially weighted subcomponents and produces the first full-grid magnitude prediction. After phase lifting, soft data consistency refreshes its acquired Fourier coefficients, and the refreshed state is re-encoded for the final coordinate query. Accordingly, the branch subcomponents are modeling surrogates associated with Eq. (5), rather than independently supervised analytic terms. Figure 2 summarizes the framework.

\begin{figure*}[t]
    \centering
    \includegraphics[width=\textwidth]{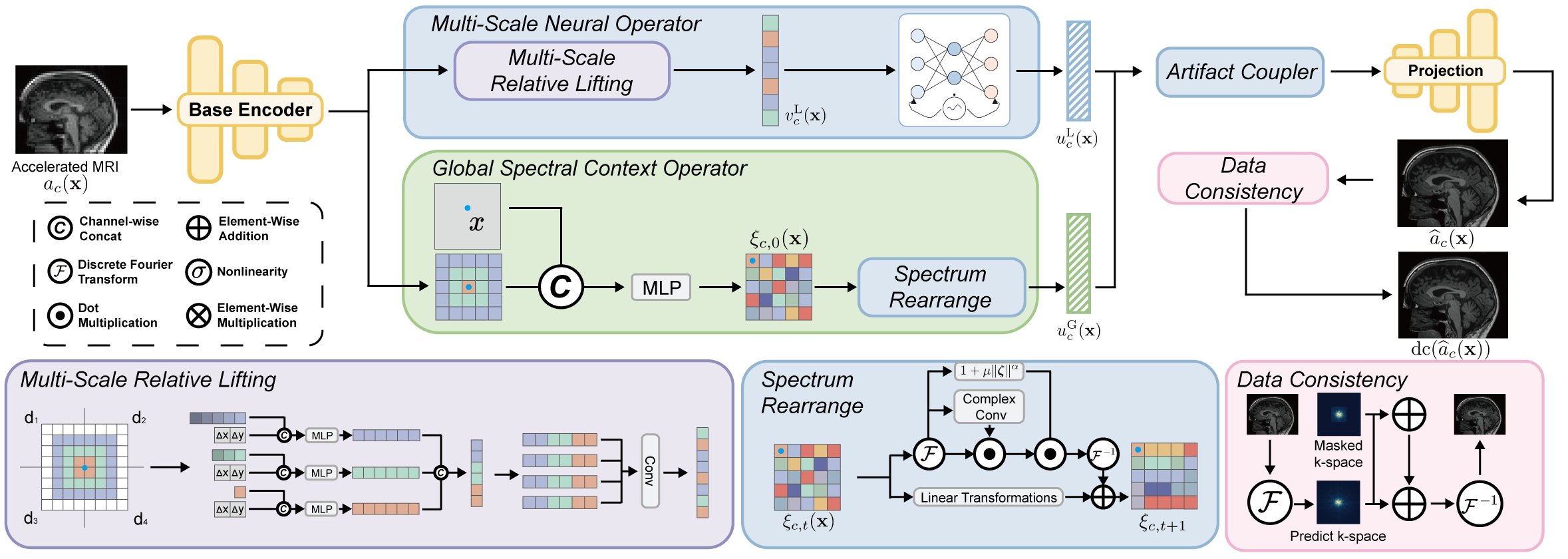}
    \caption{Overview of A-CORE, including the MSNO and GSCO operator branches, artifact coupling, the intermediate full-grid soft data-consistency refresh, and the final shared coordinate-query readout.}
    \label{fig:acore_overview}
\end{figure*}

\subsection{Unified Cartesian Spectral Inverse Problem and Artifact Decomposition}
\label{subsec:conversation_forward}

Let $\Omega_x\subset\mathbb R^2$ be a rectangular periodic image domain and let $\Omega_k$ be its Fourier-frequency domain. Spatial and frequency coordinates are denoted by $\mathbf x\in\Omega_x$ and $\bm\omega\in\Omega_k$, respectively. The fully sampled image is represented by $u:\Omega_x\rightarrow\mathbb R$, and $\mathcal F$ and $\mathcal F^{-1}$ denote the Fourier transform and its inverse. In the implementation, these are evaluated on an $N_1\times N_2$ grid; integrals in the continuous notation below are replaced by the corresponding sums. Let $c$ index an acquisition condition and let $M_c:\Omega_k\rightarrow\{0,1\}$ be its Cartesian sampling mask. The complete k-space data, acquired data, and zero-filled image are, respectively, $y=\mathcal F u$, $y_c=M_c y$, and $a_c=\mathcal F^{-1}y_c$, where products in k-space are pointwise. The exact component removed by undersampling is

\begin{equation}
    q_c^\star(\mathbf x)
    :=
    u(\mathbf x)-a_c(\mathbf x)
    =
    \mathcal F^{-1}
    \left[
        (1-M_c)y
    \right](\mathbf x).
    \label{eq:exact_missing_component}
\end{equation}

By the Fourier convolution theorem, the zero-filled image is $a_c(\mathbf x)=\int_{\Omega_x}h_c(\mathbf r)u(\mathbf x-\mathbf r) \,\mathrm d\mathbf r$, where $h_c=\mathcal F^{-1}M_c$ is the point-spread response (PSF) of the mask and $\mathbf r$ is a relative displacement. All subtractions of coordinates use the periodic boundary of $\Omega_x$. Retaining the zero-frequency coefficient gives $\int_{\Omega_x}h_c(\mathbf r)\,\mathrm d\mathbf r=1$ under the adopted Fourier normalization. Define the content-dependent undersampling-artifact response at displacement $\mathbf r$ from location $\mathbf x$ under acquisition condition $c$ as
\begin{equation}
    p_c(\mathbf x,\mathbf r)
    :=u(\mathbf x)-u(\mathbf x-\mathbf r).
    \label{eq:artifact_response}
\end{equation}
Therefore,

\begin{equation}
    q_c^\star(\mathbf x)
    =
    \int_{\Omega_x}
    h_c(\mathbf r)
    p_c(\mathbf x,\mathbf r)
    \,\mathrm d\mathbf r .
    \label{eq:missing_difference_kernel}
\end{equation}

Equation~\eqref{eq:missing_difference_kernel} shows that the mask determines the weight $h_c(\mathbf r)$ of each displacement, whereas image content determines the realized response $p_c(\mathbf x,\mathbf r)$. To organize these interactions by range, let $L_1$ and $L_2$ be the side lengths of $\Omega_x$ and represent displacements $\widetilde{\Omega}_x=[-L_1/2,L_1/2)\times[-L_2/2,L_2/2)$. For $\tau>0$, define
\begin{equation}
    \Omega_{\tau}^{\mathrm L}
    :=\left\{\mathbf r\in\widetilde{\Omega}_x:
    \|\mathbf r\|_{\infty}\leq\tau\right\},
    \qquad
    \Omega_{\tau}^{\mathrm G}
    :=\widetilde{\Omega}_x\setminus\Omega_{\tau}^{\mathrm L}.
    \label{eq:local_global_displacement_regions}
\end{equation}
Here, the superscripts $\mathrm L$ and $\mathrm G$ denote the local region and its global (nonlocal) complement, and $\|\mathbf r\|_\infty=\max(|r_1|,|r_2|)$. Splitting Equation~\eqref{eq:missing_difference_kernel} over these two regions gives

\begin{equation}
    \begin{aligned}
        q_{c,\tau}^{\mathrm L}(\mathbf x)
        &:=
        \int_{\Omega_{\tau}^{\mathrm L}}
        h_c(\mathbf r)
        p_c(\mathbf x,\mathbf r)
        \,\mathrm d\mathbf r,
        \\
        q_{c,\tau}^{\mathrm G}(\mathbf x)
        &:=
        \int_{\Omega_{\tau}^{\mathrm G}}
        h_c(\mathbf r)
        p_c(\mathbf x,\mathbf r)
        \,\mathrm d\mathbf r,
        \\
        q_c^\star(\mathbf x)
        &=
        q_{c,\tau}^{\mathrm L}(\mathbf x)
        +
        q_{c,\tau}^{\mathrm G}(\mathbf x).
    \end{aligned}
    \label{eq:local_global_identity_decomposition}
\end{equation}

The decomposition is exact for every $\tau$, but it does not uniquely identify the learned branch outputs. To characterize the effect of the nonlocal displacement region $\Omega_{\tau}^{\mathrm G}$ on different frequency components, we define its corresponding response at the two-dimensional angular frequency $\bm\omega$ as
\begin{equation}
    K_{c,\tau}^{\mathrm G}(\bm\omega)
    :=
    \int_{\Omega_{\tau}^{\mathrm G}}
    h_c(\mathbf r)
    \left(
        1-e^{-\mathrm i\bm\omega\cdot\mathbf r}
    \right)
    \,\mathrm d\mathbf r .
    \label{eq:nonlocal_frequency_response}
\end{equation}
According to Equation~\ref{eq:local_global_identity_decomposition} in the preceding section, the ratio of the residual artifact energy contributed by the nonlocal region to the total artifact energy is defined as
\begin{equation}
    R_c(\tau;u)
    =
    \frac{
        \displaystyle
        \int_{\Omega_k}
        \left|K_{c,\tau}^{\mathrm G}(\bm\omega)\right|^2
        \left|y(\bm\omega)\right|^2
        \,\mathrm d\bm\omega
    }{
        \displaystyle
        \int_{\Omega_k}
        \left[1-M_c(\bm\omega)\right]
        \left|y(\bm\omega)\right|^2
        \,\mathrm d\bm\omega
    }.
    \label{eq:image_specific_nonlocal_ratio}
\end{equation}

Equation~\eqref{eq:image_specific_nonlocal_ratio} depends explicitly on the image spectral energy $\left|y(\bm\omega)\right|^2$ and therefore on the distribution of image intensities. We summarize the typical image-domain statistics of brain MR images by the spatial correlation length $\ell_u$, defined as the relative displacement at which the normalized intensity correlation decays to $e^{-1}$ of its value at zero displacement. Thus, $\ell_u$ is an image-domain statistic that characterizes the spatial scale of intensity variation under an exponential correlation model and is estimated from the training images using the procedure detailed in Appendix~B.4. After introducing $\ell_u$, Equation~\eqref{eq:image_specific_nonlocal_ratio} can be expressed as
\begin{equation}
    R_c^{\mathrm{prior}}(\tau;\ell_u)
    =
    \frac{
        \displaystyle
        \int_{\Omega_k}
        \left|K_{c,\tau}^{\mathrm G}(\bm\omega)\right|^2
        \left(
            \ell_u^{-2}+\|\bm\omega\|_2^2
        \right)^{-3/2}
        \,\mathrm d\bm\omega
    }{
        \displaystyle
        \int_{\Omega_k}
        \left[1-M_c(\bm\omega)\right]
        \left(
            \ell_u^{-2}+\|\bm\omega\|_2^2
        \right)^{-3/2}
        \,\mathrm d\bm\omega
    }.
    \label{eq:prior_nonlocal_energy_ratio}
\end{equation}

For the $\mathrm{AF}=16$ acquisition setting, we estimated $\ell_u$ from a sampled subset of the training data and obtained an average of approximately $9.09$ pixels. Additional MRI samples from other anatomical regions yielded comparable correlation lengths, and simulations showed that the overall shape of the curve in Equation~\eqref{eq:prior_nonlocal_energy_ratio} remained stable. These observations indicate that the boundary selection is not specific to the sampled brain images. Applying $R_c^{\mathrm{prior}}(\tau;9.09)<0.1$ on the integer pixel grid gives $\tau=6$. We therefore use $\tau=6$ as the boundary between the near- and far-field regimes.

\subsection{Local Artifact Representation and MSNO}
\label{subsec:conversation_local_finite}

We measure spatial coordinates in pixel units and choose $\tau$ as a positive integer in the implementation. The nonzero integer offsets satisfying $0<\|\mathbf r\|_\infty\leq\tau$ then produce exactly $(2\tau+1)^2-1$ local differences $p_c(\mathbf x,\mathbf r)$. Hence, the local response can be represented using a finite collection of coordinate-dependent local modes, without introducing a separate symbol for every offset.

To share these modes across AF conditions within a fixed mask family, we use the isotropic sampling rate prompt $\mathbf s_c=(\mathrm{AF}_c^{-1/2},\mathrm{AF}_c^{-1/2})$, whose two entries serve as normalized sampling rate hints along the two frequency axes. Let $\varphi_c=P_{\mathrm{enc}}(a_c)$ denote the encoded image feature field shared by the local and global branches. At a target location $\mathbf x$, the local input contains $(\mathbf r,\varphi_c(\mathbf x-\mathbf r),\mathbf s_c)$ for every $\mathbf r\in\Omega_{\tau}^{\mathrm L}$. We denote the resulting neighborhood lifting by $v_c^{\mathrm L}(\mathbf x)=P_{\mathrm{in}}^{\mathrm L} (\varphi_c;\mathbf x,\tau,\mathbf s_c)$. In the implementation, the entries for each offset are concatenated along the channel dimension, the descriptors for all offsets are then concatenated, and the combined vector is lifted by $P_{\mathrm{in}}^{\mathrm L}$; the function notation suppresses these explicit concatenation operations. Let $J$ be the number of shared local modes, and let $m\in\{1,\ldots,J\}$ index these modes. Define

\begin{equation}
    \Phi_{m,c}[v_c^{\mathrm L}](\mathbf x)
    =\int_{\Omega_{\tau}^{\mathrm L}}
    \mathcal O_m
    \left(v_c^{\mathrm L}(\mathbf x),\mathbf r\right)
    \,\mathrm d\mathbf r.
    \label{eq:conversation_local_coordinate_mode}
\end{equation}

\noindent Multi-Scale Neural Operator (MSNO) is then defined as

\begin{equation}
    u_c^{\mathrm L}(\mathbf x)
    =\sum_{m=1}^{J}
    \beta_{\theta,m}\left(v_c^{\mathrm L}(\mathbf x)\right)
    \Phi_{m,c}[v_c^{\mathrm L}](\mathbf x).
    \label{eq:conversation_local_neural_operator}
\end{equation}

Here, \(O_m\) maps the lifted neighborhood and query offset to a learnable mode contribution, while \(\beta_{\theta,m}\) assigns its content-dependent weight; \(\theta\) denotes the trainable parameters. The MSNO output \(u_c^L\) is an unmodulated local response proposal. After coupling, \(\gamma_c u_c^L\) forms the learned local subcomponent associated with \(q_{c,\tau}^L\) in Eq. (5), without enforcing equality.

\subsection{Long-Range Periodic Artifacts and GSCO}
\label{subsec:conversation_global_periodicity}

The global component $q_{c,\tau}^{\mathrm G}$ in Eq.~\eqref{eq:local_global_identity_decomposition} aggregates the responses $p_c(\mathbf x,\mathbf r)$ over long range displacements, weighted by the mask PSF $h_c(\mathbf r)$. On the $N_1\times N_2$ discrete Fourier transform (DFT) grid, $h_c$ is periodic, so its distant side lobes inherit a mask dependent periodic structure. For regular Cartesian undersampling with sampling period $R_j$ along axis $j$, this structure produces folding at an interval of $N_j/R_j$ pixels, retaining a contiguous central frequency band instead produces long range ringing under the periodic image boundary.

Motivated by this global term, we construct the Global Spectral Context Operator (GSCO), which combines absolute coordinates and encoded image features with a shared learnable AF-conditioned invertible spectral transform. We denote its global feature field by \(\xi_{c,t}\) to distinguish it from the local feature \(v_c^L\), where \(t\) is the GSCO layer index and \(t=0\) denotes the feature field before spectral updates. Using the sampling-rate prompt \(s_c\) defined above, the initial feature field is

\begin{equation}
    \xi_{c,0}(\mathbf x)
    =g_{\theta}^{\mathrm G}\!\left(
    \left[\varphi_c(\mathbf x),
    \frac{x_1}{N_1},\frac{x_2}{N_2},
    \mathbf s_c\right]\right),
    \label{eq:conversation_global_input_function}
\end{equation}
where $(\cdot)$ denote channel concatenation and $g_{\theta}^{\mathrm G}$ is a pointwise multilayer perceptron within GSCO. It jointly encodes the normalized absolute coordinate, the corresponding encoded pixel feature $\varphi_c(\mathbf x)$, and the sampling rate prompt.

For regular Cartesian undersampling, it places coefficients belonging to the same aliasing class in adjacent class channels. This operation enables GSCO to model the different long range periodic responses associated with different AFs, while the feature values retain the image-dependent factor represented by $p_c$ in Eq.~\eqref{eq:local_global_identity_decomposition}. Let $K$ be the number of global layers. For layer index $t<K$, the update is

\begin{equation}
    \xi_{c,t+1}
    =\sigma\left(
        W_t \xi_{c,t}
        +\mathcal F^{-1}
        \Psi_t\left[
            \mathcal F\xi_{c,t}
        \right]
    \right),
    \label{eq:conversation_global_operator_layer}
\end{equation}

Here, $W_t$ is a learned pointwise channel map, $\sigma$ is an activation, and $\Psi_t$ is a learned nonlinear mixer over spatial frequency locations and AF-specific aliasing-class channels in the rearranged domain. After $K$ layers, the learned pointwise projection $P_{\mathrm{out}}^{\mathrm G}$ gives

\begin{equation}
    u_c^{\mathrm G}
    =P_{\mathrm{out}}^{\mathrm G}\xi_{c,K},
    \label{eq:conversation_global_neural_operator}
\end{equation}

The GSCO output \(u_c^G\) is an unmodulated global-response proposal. In Eq. (14), \([1-\gamma_c]u_c^G\) forms the learned global subcomponent associated with \(q_{c,\tau}^G\), without enforcing equality. Full image spectral updates provide AF-dependent long range context, while absolute coordinates and image features modulate its spatial manifestation.

\subsection{Artifact Coupling and Data-Consistency Refresh}
\label{subsec:conversation_fusion}

The local and global branch outputs \(u_c^L\) and \(u_c^G\) are unmodulated proposals coupled by the pointwise AC function \(P\). It produces a spatial weight and defines the modeled subcomponents and the first full grid prediction as
\[
\begin{aligned}
\gamma_c(x)
&=\operatorname{sigmoid}\!
  \left(P([u_c^L(x),u_c^G(x)])\right),\\
\widehat q_{c,\tau}^{L}(x)
&=\gamma_c(x)u_c^L(x),\qquad
\widehat q_{c,\tau}^{G}(x)
 =[1-\gamma_c(x)]u_c^G(x),\\
\widehat a_c(x)
&=a_c(x)+\widehat q_{c,\tau}^{L}(x)
          +\widehat q_{c,\tau}^{G}(x).
\end{aligned}
\]
Here, $\widehat q_{c,\tau}^{L}$ and $\widehat q_{c,\tau}^{G}$ are learned corrections associated with Eq.~\eqref{eq:local_global_identity_decomposition}, but need not uniquely identify its analytic terms; $\widehat a_c$ is the first full-grid prediction. After complex phase lifting, let $k_c^{(0)}$ denote the Fourier representation of the lifted state. The implemented soft-DC refresh and final readout are
\begin{equation}
\begin{aligned}
k_c^{(1)}
&=k_c^{(0)}
+\tfrac{1}{2}M_c\odot
\bigl(y_c-k_c^{(0)}\bigr),\\
\widehat u_c(x)
&=\mathcal Q_{\theta}^{(2)}
\!\left(
x;\operatorname{sg}\!\left(\mathcal F^{-1}k_c^{(1)}\right),c
\right).
\end{aligned}
\label{eq:soft_dc_query}
\end{equation}
Here, $\operatorname{sg}(\cdot)$ denotes stop-gradient, and $\mathcal Q_{\theta}^{(2)}$ includes the second coordinate query and its learnable residual prediction. Since $M_c\odot(k_c^{(1)}-y_c) =\tfrac{1}{2}M_c\odot(k_c^{(0)}-y_c)$, the refresh halves rather than eliminates the sampled location residual. It is therefore an intermediate update instead of a final projection, and exact data consistency is not imposed on $\widehat u_c$. The model is optimized using $\mathcal L_{\mathrm{img}}=\lVert\widehat u_c-u\rVert_1$.

\section{Experiments}

\begin{figure*}[!t]
    \centering
    \includegraphics[width=\textwidth]{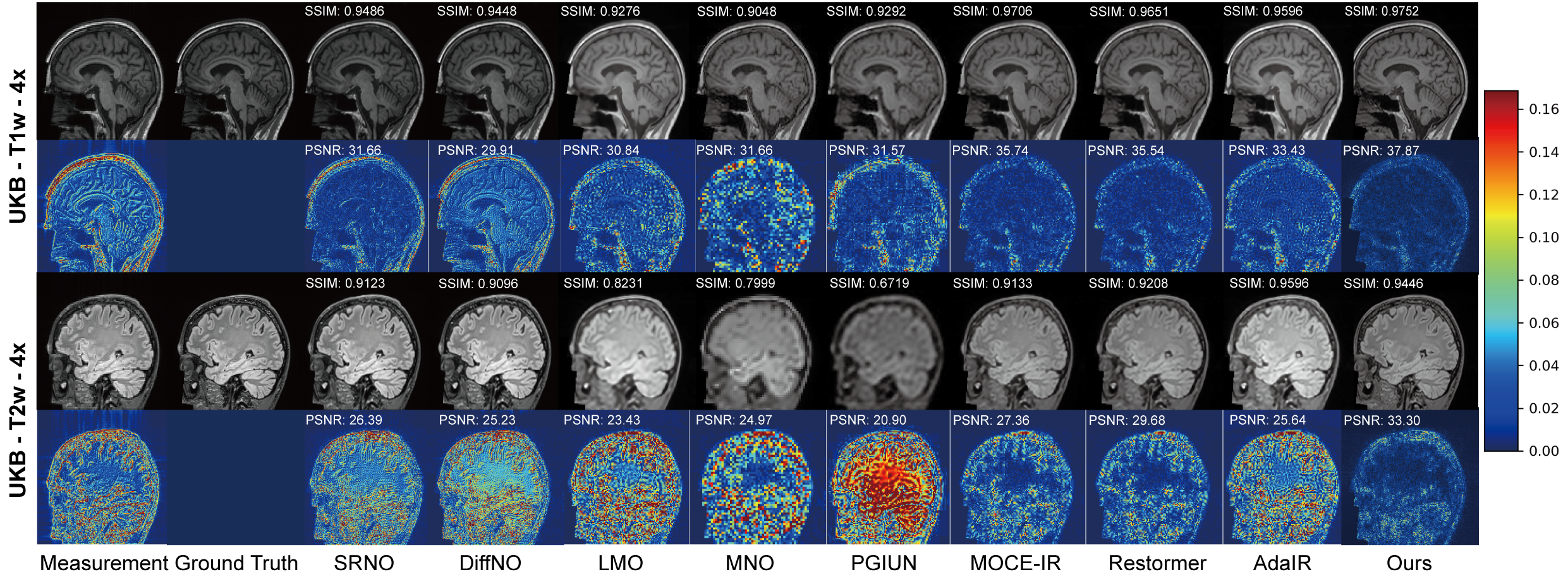}
    \caption{Qualitative comparison on UKB at $4\times$ acceleration. For each sequence, reconstructed images and error maps use a shared display range. The comparison visualizes spatially extended residual artifacts together with the preservation of fine anatomical boundaries.}
    \label{fig:res}
\end{figure*}

We design the experiments around four questions: (1) whether A-CORE improves reconstruction at acceleration factors (AFs) represented during multi-condition training; (2) whether the learned reconstruction framework transfers to unseen AFs, MR sequences, datasets, and modalities; (3) whether MSNO, GSCO, AC, and their asymmetric coordinate representations contribute to performance; and (4) whether the decomposition-motivated branch asymmetry and adaptive coupling provide complementary empirical benefits.

\subsection{Experimental Settings}
\label{sec:dataset}

\subsubsection{Datasets and protocols.}
\textbf{UK Biobank (UKB).} UKB provides 44,500 T1w training subjects and 4,950 disjoint T1w test subjects (316K slices per AF). Testing the T1w checkpoint on 4,950 sampled UKB-T2w cases evaluates zero-shot cross-sequence transfer~\cite{Littlejohns2020TheDirections}.

\textbf{IXI brain.} IXI-T1, IXI-T2, and IXI-MRA each contain 570 cases (27K slices per modality and AF) for zero-shot dataset-shift and cross-modality angiographic transfer evaluation~\cite{IXIDataset}.

\textbf{fastMRI brain.} fastMRI uses subject-disjoint splits of 9,054 training and 1,005 test cases (48K slices per AF)~\cite{Muckley2021ResultsReconstruction}. We train a separate A-CORE model from raw complex $k$-space using the compared methods' preprocessing, two-dimensional Poisson-disc masks, and evaluation protocol.

\textbf{Acceleration protocol.} Training covers AFs in $[4,16]$. UKB uses centered two-dimensional rectangular Cartesian masks; fastMRI uses two-dimensional Poisson-disc masks. The unseen $20\times$ conditions evaluate OOD AF extrapolation within each mask family, alone or combined with sequence, dataset, or modality shifts. The datasets use independently trained models under their respective mask protocols.

\begin{table*}[tbp]
\centering
\begingroup
\small
\setlength{\tabcolsep}{1pt}
\renewcommand{\arraystretch}{1.02}
\ExplSyntaxOn
\cs_new:Npn \table_ssim_pct_aux:w 0.#1#2#3\q_stop {#1#2.#3}
\cs_new:Npn \table_ssim_pct:n #1
  {\fp_compare:nNnTF {#1} = {0} {0.0} {\table_ssim_pct_aux:w #1\q_stop}}
\newcommand{\ssimpct}[1]{\table_ssim_pct:n{#1}}
\ExplSyntaxOff
\newcommand{\best}[1]{\textbf{#1}}
\newcommand{\second}[1]{\underline{#1}}
\begin{tabular*}{\textwidth}{@{\extracolsep{\fill}}cl*{12}{c}@{}}
\toprule
\multirow{2}{*}{Dataset} & \multirow{2}{*}{Method}
& \multicolumn{4}{c}{$4\times$ (lower)}
& \multicolumn{4}{c}{$16\times$ (upper)}
& \multicolumn{4}{c}{$20\times$ (AF OOD)} \\
\cmidrule(lr){3-6}\cmidrule(lr){7-10}\cmidrule(lr){11-14}
& & PSNR & SSIM & KCE & nHFEN
& PSNR & SSIM & KCE & nHFEN
& PSNR & SSIM & KCE & nHFEN \\
\midrule
\multirow{9}{*}{\rotatebox{90}{UKB-T1}} & SRNO & 39.53 & \ssimpct{0.973} & 0.045 & \second{0.630} & \second{35.23} & \second{\ssimpct{0.917}} & 0.037 & \second{0.889} & \second{33.72} & \second{\ssimpct{0.883}} & \second{0.038} & 0.967 \\
 & DiffNO & 38.83 & \ssimpct{0.948} & \second{0.035} & 0.719 & 33.85 & \ssimpct{0.836} & 0.048 & 0.950 & 33.20 & \ssimpct{0.808} & 0.052 & \second{0.965} \\
 & MNO & 32.53 & \ssimpct{0.893} & 0.117 & 0.822 & 30.06 & \ssimpct{0.790} & 0.097 & 0.975 & 29.23 & \ssimpct{0.745} & 0.105 & 1.020 \\
 & LMO & 34.19 & \ssimpct{0.918} & 0.999 & 0.957 & 31.96 & \ssimpct{0.883} & 1.228 & 1.509 & 28.78 & \ssimpct{0.812} & 1.291 & 1.847 \\
 & PDAC & 30.87 & \ssimpct{0.754} & 0.920 & 0.805 & 29.44 & \ssimpct{0.692} & 0.875 & 0.995 & 29.18 & \ssimpct{0.648} & 0.887 & 1.009 \\
 & Unified MRI & \second{40.17} & \second{\ssimpct{0.975}} & 4.258 & 4.484 & 34.77 & \ssimpct{0.907} & 3.864 & 3.759 & 32.55 & \ssimpct{0.862} & 3.710 & 3.795 \\
 & AdaIR & 37.92 & \ssimpct{0.952} & 0.115 & 0.806 & 33.84 & \ssimpct{0.884} & 0.103 & 1.011 & 33.11 & \ssimpct{0.860} & 0.106 & 1.032 \\
 & MOCE-IR & 38.48 & \ssimpct{0.961} & 0.041 & 0.692 & 33.84 & \ssimpct{0.884} & \second{0.036} & 0.948 & 32.10 & \ssimpct{0.833} & 0.091 & 1.041 \\
 & \textbf{A-CORE} & \best{41.42} & \best{\ssimpct{0.982}} & \best{0.028} & \best{0.534} & \best{35.92} & \best{\ssimpct{0.934}} & \best{0.033} & \best{0.773} & \best{35.11} & \best{\ssimpct{0.919}} & \best{0.035} & \best{0.805} \\
\midrule
\multirow{9}{*}{\rotatebox{90}{UKB-T2}} & SRNO & 38.97 & \ssimpct{0.957} & \second{0.036} & 0.701 & 34.38 & \ssimpct{0.867} & \second{0.041} & \second{0.936} & \second{33.89} & \ssimpct{0.833} & \second{0.039} & \second{0.948} \\
 & DiffNO & 39.89 & \ssimpct{0.950} & 0.037 & \second{0.673} & 34.25 & \ssimpct{0.817} & 0.046 & 0.960 & 33.67 & \ssimpct{0.791} & 0.047 & 0.974 \\
 & MNO & 32.89 & \ssimpct{0.860} & 1.229 & 8.516 & 30.66 & \ssimpct{0.742} & 1.171 & 8.517 & 30.21 & \ssimpct{0.707} & 1.162 & 8.517 \\
 & LMO & 33.14 & \ssimpct{0.877} & 0.891 & 3.232 & 31.77 & \ssimpct{0.786} & 0.995 & 3.203 & 30.58 & \ssimpct{0.739} & 1.117 & 3.481 \\
 & PDAC & 30.50 & \ssimpct{0.741} & 0.894 & 0.796 & 29.97 & \ssimpct{0.657} & 0.867 & 1.005 & 29.46 & \ssimpct{0.608} & 0.870 & 1.023 \\
 & Unified MRI & \second{40.64} & \second{\ssimpct{0.970}} & 9.590 & 4.009 & \second{34.64} & \second{\ssimpct{0.874}} & 17.870 & 4.648 & 33.47 & \second{\ssimpct{0.839}} & 18.735 & 4.631 \\
 & AdaIR & 38.86 & \ssimpct{0.947} & 0.191 & 0.799 & 34.19 & \ssimpct{0.853} & 0.257 & 1.035 & 33.59 & \ssimpct{0.830} & 0.281 & 1.050 \\
 & MOCE-IR & 38.43 & \ssimpct{0.946} & 0.050 & 0.732 & 34.19 & \ssimpct{0.853} & \second{0.041} & 0.951 & 33.26 & \ssimpct{0.815} & 0.048 & 0.980 \\
 & \textbf{A-CORE} & \best{41.08} & \best{\ssimpct{0.971}} & \best{0.032} & \best{0.620} & \best{35.09} & \best{\ssimpct{0.880}} & \best{0.029} & \best{0.927} & \best{34.22} & \best{\ssimpct{0.850}} & \best{0.028} & \best{0.926} \\
\midrule
\multirow{9}{*}{\rotatebox{90}{IXI-T1}} & SRNO & 41.17 & \ssimpct{0.974} & 0.037 & \second{0.580} & \second{35.81} & \second{\ssimpct{0.931}} & \second{0.035} & \second{0.896} & \second{35.45} & \second{\ssimpct{0.906}} & \second{0.037} & 0.963 \\
 & DiffNO & \second{41.79} & \ssimpct{0.969} & 0.038 & 0.640 & 35.69 & \ssimpct{0.871} & 0.049 & 0.942 & 35.00 & \ssimpct{0.847} & 0.052 & \second{0.960} \\
 & MNO & 33.30 & \ssimpct{0.907} & 0.120 & 0.861 & 30.88 & \ssimpct{0.824} & 0.102 & 1.017 & 30.11 & \ssimpct{0.789} & 0.110 & 1.058 \\
 & LMO & 35.01 & \ssimpct{0.947} & 0.978 & 1.210 & 32.86 & \ssimpct{0.915} & 1.081 & 1.337 & 31.79 & \ssimpct{0.860} & 0.463 & 1.569 \\
 & PDAC & 29.49 & \ssimpct{0.665} & 1.077 & 0.794 & 29.94 & \ssimpct{0.621} & 1.088 & 1.021 & 29.36 & \ssimpct{0.566} & 1.092 & 1.033 \\
 & Unified MRI & 41.27 & \second{\ssimpct{0.981}} & \second{0.028} & 0.588 & 35.03 & \ssimpct{0.915} & 0.049 & 0.897 & 32.91 & \ssimpct{0.877} & 0.076 & 1.020 \\
 & AdaIR & 38.93 & \ssimpct{0.959} & 0.075 & 0.691 & 33.90 & \ssimpct{0.884} & 0.065 & 0.949 & 33.00 & \ssimpct{0.860} & 0.064 & 0.981 \\
 & MOCE-IR & 38.80 & \ssimpct{0.964} & 0.054 & 0.714 & 34.28 & \ssimpct{0.897} & 0.046 & 0.968 & 32.54 & \ssimpct{0.850} & 0.057 & 1.052 \\
 & \textbf{A-CORE} & \best{43.17} & \best{\ssimpct{0.984}} & \best{0.026} & \best{0.560} & \best{36.67} & \best{\ssimpct{0.934}} & \best{0.029} & \best{0.868} & \best{35.90} & \best{\ssimpct{0.921}} & \best{0.030} & \best{0.898} \\
\midrule
\multirow{9}{*}{\rotatebox{90}{IXI-T2}} & SRNO & \second{42.66} & \ssimpct{0.976} & 0.044 & \second{0.558} & \second{35.88} & \second{\ssimpct{0.932}} & 0.056 & \second{0.918} & \second{34.65} & \ssimpct{0.866} & 0.061 & 0.967 \\
 & DiffNO & 40.83 & \ssimpct{0.970} & \second{0.038} & 0.655 & 34.87 & \ssimpct{0.885} & 0.052 & 0.949 & 34.21 & \ssimpct{0.864} & 0.055 & \second{0.964} \\
 & MNO & 32.37 & \ssimpct{0.905} & 0.125 & 0.832 & 29.90 & \ssimpct{0.814} & 0.096 & 0.979 & 29.14 & \ssimpct{0.780} & 0.105 & 1.018 \\
 & LMO & \multicolumn{4}{c}{--} & \multicolumn{4}{c}{--} & \multicolumn{4}{c}{--} \\
 & PDAC & 28.86 & \ssimpct{0.717} & 1.123 & 0.760 & 28.68 & \ssimpct{0.685} & 1.129 & 0.984 & 28.11 & \ssimpct{0.633} & 1.116 & 0.998 \\
 & Unified MRI & 39.91 & \second{\ssimpct{0.983}} & 0.061 & 0.603 & 32.37 & \ssimpct{0.920} & 0.088 & 0.930 & 30.65 & \second{\ssimpct{0.884}} & 0.097 & 1.026 \\
 & AdaIR & 37.43 & \ssimpct{0.960} & 0.053 & 0.652 & 31.67 & \ssimpct{0.890} & \best{0.043} & 0.965 & 30.80 & \ssimpct{0.867} & \second{0.040} & 0.988 \\
 & MOCE-IR & 36.97 & \ssimpct{0.961} & 0.055 & 0.733 & 32.91 & \ssimpct{0.897} & \second{0.045} & 0.952 & 31.45 & \ssimpct{0.853} & 0.059 & 1.016 \\
 & \textbf{A-CORE} & \best{45.38} & \best{\ssimpct{0.986}} & \best{0.033} & \best{0.536} & \best{39.08} & \best{\ssimpct{0.938}} & 0.063 & \best{0.909} & \best{38.34} & \best{\ssimpct{0.915}} & \best{0.029} & \best{0.944} \\
\midrule
\multirow{9}{*}{\rotatebox{90}{IXI-MRA}} & SRNO & \second{43.39} & \ssimpct{0.953} & \second{0.046} & \second{0.831} & \second{40.64} & \ssimpct{0.924} & \best{0.025} & \best{0.967} & \second{39.98} & \ssimpct{0.905} & \second{0.027} & \second{0.988} \\
 & DiffNO & 42.73 & \ssimpct{0.958} & 0.052 & 0.863 & 40.09 & \ssimpct{0.924} & \second{0.047} & 0.986 & 39.79 & \second{\ssimpct{0.918}} & 0.049 & 0.991 \\
 & MNO & 39.63 & \ssimpct{0.920} & 0.173 & 0.905 & 38.16 & \ssimpct{0.879} & 0.131 & 0.990 & 37.80 & \ssimpct{0.866} & 0.135 & 1.004 \\
 & LMO & \multicolumn{4}{c}{--} & \multicolumn{4}{c}{--} & \multicolumn{4}{c}{--} \\
 & PDAC & 33.11 & \ssimpct{0.782} & 1.039 & 0.896 & 32.46 & \ssimpct{0.739} & 1.019 & 1.011 & 32.14 & \ssimpct{0.726} & 1.010 & 1.012 \\
 & Unified MRI & 39.04 & \ssimpct{0.941} & 0.055 & 0.842 & 36.73 & \ssimpct{0.908} & 0.048 & 0.979 & 35.82 & \ssimpct{0.892} & 0.029 & 1.011 \\
 & AdaIR & 38.43 & \ssimpct{0.921} & 0.083 & 0.880 & 36.13 & \ssimpct{0.880} & 0.059 & 0.996 & 35.81 & \ssimpct{0.873} & 0.056 & 1.001 \\
 & MOCE-IR & 43.06 & \second{\ssimpct{0.959}} & 0.072 & 0.836 & 40.53 & \second{\ssimpct{0.931}} & 0.056 & \second{0.970} & 39.57 & \ssimpct{0.912} & 0.063 & 1.001 \\
 & \textbf{A-CORE} & \best{45.15} & \best{\ssimpct{0.963}} & \best{0.042} & \best{0.812} & \best{42.50} & \best{\ssimpct{0.941}} & \best{0.025} & 0.973 & \best{42.18} & \best{\ssimpct{0.925}} & \best{0.017} & \best{0.981} \\
\midrule
\multirow{6}{*}{\rotatebox{90}{Ablation}} & w/o MSNO & 39.99 & \ssimpct{0.966} & 0.057 & 0.600 & 35.37 & \ssimpct{0.919} & 0.049 & 0.803 & 34.48 & \ssimpct{0.903} & 0.054 & 0.837 \\
 & w/o GSCO & 38.74 & \ssimpct{0.957} & 0.079 & 0.643 & 34.99 & \ssimpct{0.915} & 0.058 & 0.808 & 34.14 & \ssimpct{0.893} & 0.062 & 0.844 \\
 & fixed fusion & 35.61 & \ssimpct{0.917} & 0.145 & 0.787 & 34.46 & \ssimpct{0.894} & 0.085 & 0.828 & 33.47 & \ssimpct{0.871} & 0.086 & 0.867 \\
 & Smaller $\tau$ & 37.38 & \ssimpct{0.939} & 0.106 & 0.705 & 34.87 & \ssimpct{0.903} & 0.069 & 0.816 & 34.00 & \ssimpct{0.884} & 0.072 & 0.854 \\
 & w/o rel. coord. & 41.00 & \ssimpct{0.981} & 0.037 & 0.551 & 35.54 & \ssimpct{0.927} & 0.038 & 0.796 & 34.72 & \ssimpct{0.910} & 0.043 & 0.828 \\
 & w/o abs. coord. & 41.04 & \ssimpct{0.979} & 0.030 & 0.553 & 35.46 & \ssimpct{0.919} & 0.043 & 0.799 & 34.61 & \ssimpct{0.902} & 0.052 & 0.831 \\
\bottomrule
\end{tabular*}
\caption{Reconstruction across five image domains and targeted ablation settings at the lower training bound ($4\times$), upper training bound ($16\times$), and held-out acceleration ($20\times$, AF OOD). UKB-T1 is the in-distribution image domain; UKB-T2 and the IXI blocks introduce sequence, dataset, and modality shifts. Separate columns report PSNR, SSIM (\%), KCE, and nHFEN for each AF. Dashes denote unavailable evaluations. Best and second-best results are shown in bold and underlined, respectively. Ablation entries are excluded from the ranking.}
\label{tab:ukb_res}
\endgroup
\end{table*}

\subsubsection{Baselines.}
We compare with representative operator-based reconstruction methods: SRNO, DiffNO, MNO, LMO, PDAC, and Unified MRI~\cite{Wei2023Super-ResolutionOperator, LiuDifffno:Operator,Zheng2024Alias-FreeOperator,Li2025LMO:Reconstruction, WangProgressiveMri,Jiang2024PGIUN:MRI,jatyani2025unified}. We also include the image-restoration methods Restormer, AdaIR, and MOCE-IR~\cite{ WaqasZamirRestormer:Restoration,CuiAdair:Modulation, ZamfirComplexityRestoration}. Rather than exhaustively including all existing approaches, we select representative baselines that achieve competitive in-domain reconstruction performance and demonstrate robust cross-domain generalization under the unified evaluation protocol.

\subsubsection{Metrics and Implementation.}

PSNR and SSIM measure global fidelity and structural similarity, whereas nHFEN measures high-frequency boundary error. KCE is the normalized discrepancy between \(M_c\mathcal F\widehat u_c\) and \(y_c\) in each method's final output. Metrics are computed per volume and averaged across the cohort; higher PSNR and SSIM and lower nHFEN and KCE are better. Soft DC is internal to A-CORE and is not appended to the baselines. A-CORE uses EDSR~\cite{Lim2017EnhancedSuper-Resolution} as its base encoder and Adam for 30 epochs (learning rate $4\times10^{-5}$, batch size 192) on two NVIDIA A800 GPUs. Each baseline retains its original architecture and follows its officially recommended training schedule and hyperparameter range, with the checkpoint selected at observed convergence.

\subsection{Reconstruction with Different AFs}

Bold and underlined values denote the best and second-best completed results, respectively. We evaluate different reconstruction models over a continuous range of AFs on the UKB-T1 test set. Owing to space limitations, we report the lower and upper bounds of the training range ($4\times$ and $16\times$), together with unseen AF ($20\times$). A-CORE achieves state-of-the-art performance across all reported metrics and AF settings. In particular, its consistently low KCE indicates excellent agreement with the acquired measurements and demonstrates a strong capacity to model the in-domain acquisition distribution.

\textbf{External fastMRI benchmark.} All methods are trained on the same fastMRI split and Poisson-disc undersampling masks using their original architectures, officially recommended training schedules, and hyperparameter search ranges. Table~\ref{tab:fastmri} evaluates external benchmark reproducibility. A-CORE achieves state-of-the-art reconstruction performance under the matched data and evaluation protocol.

\begin{table}[tbp]
\centering
\footnotesize
\setlength{\tabcolsep}{2pt}
\begin{tabular*}{\columnwidth}{@{\extracolsep{\fill}}lcc@{\hspace{4pt}}lcc@{}}
\toprule
Method & PSNR $\uparrow$ & SSIM $\uparrow$ & Method & PSNR $\uparrow$ & SSIM $\uparrow$ \\
\midrule
SRNO        & 36.04 & 0.9037 & DiffNO          & 36.16  & 0.9058 \\
MNO         & 31.13 & 0.8429 & LMO             & 32.13  & 0.8908 \\
PDAC        & 29.88 & 0.7051 & Unified MRI     & 36.26  & 0.9133 \\
Restormer   & \underline{37.54} & \underline{0.9526} & AdaIR & 35.86 & 0.9271 \\
MOCE-IR     & 36.01 & 0.9333 & \textbf{A-CORE} & \textbf{41.46} & \textbf{0.9691} \\
\bottomrule
\end{tabular*}
\caption{External fastMRI benchmark averaged over the seen acceleration factors $4\times$, $8\times$, and $16\times$. All methods use the same fastMRI split, Poisson-disc undersampling masks, and evaluation protocol while retaining their method-specific architectures and training settings.}
\label{tab:fastmri}
\end{table}

\subsection{Generalization to Unseen AFs and Image Domains}

All comparison methods are trained on UKB-T1 using their original architectures, officially recommended training schedules, and hyperparameter search ranges, with final checkpoints selected according to observed convergence. They are then evaluated without target domain adaptation on UKB-T2, IXI-T1, IXI-T2, and IXI-MRA. These zero-shot evaluations respectively probe generalization across MR sequences, datasets, and modalities. A-CORE achieves SOTA overall performance across the evaluated targets and metrics, including strong measurement consistency and preservation of high frequency anatomical detail. This consistent transfer supports the transferability of the proposed response parameterization beyond the distribution of the training domain.

\subsection{Ablation Studies}

We evaluate six ablation variants under the same training settings as shown in Table~\ref{tab:ukb_res}. Removing MSNO reduces reconstruction quality, supporting the utility of the local proposal branch. Removing GSCO produces a further decline, supporting complementary global context. Replacing AC with fixed fusion weakens adaptive coordination of the two proposals. Reducing \(\tau\) lowers performance under the selected range prior. Removing relative or absolute coordinates also degrades the corresponding branch design. Together, these results show that the components contribute to reconstruction and AF generalization.

\section{Conclusion}

We presented A-CORE, an Artifact Coupling Operator for Accelerated Brain MRI Reconstruction. Using the range decomposition of Cartesian undersampling as a structural prior, MSNO and GSCO form complementary local and global proposals, AC produces spatially weighted subcomponents, an intermediate soft data-consistency update refreshes acquired coefficients, and a shared second query yields the final magnitude reconstruction. Across UKB, fastMRI, and IXI, A-CORE performs strongly at observed and unseen acceleration factors and transfers across MR sequences, datasets, and modalities. Ablations support the asymmetric branches, artifact coupling, and AF conditioning without requiring identifiable analytic components. One limitation remains. The statistically determined response-energy boundary requires task-specific response statistics and recalibration in other domains, particularly computer vision.

\section*{Acknowledgments}
This work was supported by the Brain Networks and Brain-Inspired Intelligence Science Breakthrough Pilot Project (Grant No. JYB2025XDXM504) and the National Science and Technology Major Project for New Generation Artificial Intelligence (Grant No. 2025ZD0124201). Additional support was provided by the National Natural Science Foundation of China through its General Program (Grant No. 62676311) and Young Scientists Fund (Grant Nos. 62603534 and 62601639). This research has been conducted using the UK Biobank Resource under Application Number [xxxxx].

\bibliography{references_fix}

\end{document}